# Agentic AI for Real-World Evidence–Driven Eligibility Optimization in Clinical Trials

Xiaodi Li, Ph.D.[1], Sai Vuruma, M.S.[1], Sunyang Fu, Ph.D., M.HI.[2], Maria Vassilaki, M.D., Ph.D.[3], and Nansu Zong, Ph.D.[1, *]

[1]Department of Artificial Intelligence and Informatics, Mayo Clinic, Rochester, MN, USA; [2]Department of Quantitative and Systems Health Sciences, Dell Medical School, The University of Texas at Austin, Austin, TX, USA; [3]Department of Quantitative Health Sciences, Mayo Clinic, Rochester, MN, USA

[*] Corresponding authors. Email: Zong.Nansu@mayo.edu

# Abstract

Objective: To develop and evaluate an agentic artificial intelligence (AI) framework for optimizing clinical trial eligibility criteria by integrating trial protocol information, real-world cohort feasibility, and treatment-outcome heterogeneity, using the Alzheimer’s disease trial NCT00428389 and real-world clinical data as the evaluation setting.

Methods: We adapted the reference trial to observable longitudinal medication trajectories in Mayo Clinic data, defining donepezil-only, donepezil-to-rivastigmine switching, and rivastigmine-only cohorts. Eligibility criteria were operationalized and classified as strict inclusion, strict exclusion, confounder, or operational/drop criteria by integrating protocol information, clinical knowledge, real-world observability, and physician review. Twenty-five-week adverse events were evaluated using propensity-score matching and adjusted Cox proportional hazards models. Because neither rivastigmine-related strategy showed a statistically significant association in the overall analysis, HTE Optimization Agent was incorporated into the agentic optimization workflow to identify clinically interpretable predicted-benefit and predicted-risk eligibility subgroups.

Results: In the overall propensity-matched analyses, the estimated treatment effects on 25-week adverse-event risk were not statistically significant for either donepezil-to-rivastigmine switching (HR = 1.014, 95% CI: 0.572–1.800; $P = 0.9613$) or rivastigmine-only treatment (HR = 1.068, 95% CI: 0.848–1.345; $P = 0.5777$) compared with their respective donepezil-only controls. Following optimization, switching was associated with lower adverse-event hazard in the predicted-benefit subgroup (HR = 0.434, 95% CI: 0.205–0.917; $P = 0.0287$) and higher hazard in the predicted-risk subgroup (HR = 2.608, 95% CI: 1.147–5.930; $P = 0.0222$). Rivastigmine-only treatment showed a similar pattern, with lower hazard in the predicted-benefit subgroup (HR = 0.405, 95% CI: 0.198–0.827; $P = 0.0132$) and higher hazard in the predicted-risk subgroup (HR = 1.449, 95% CI: 1.040–2.018; $P = 0.0282$).

Conclusion: Agentic AI can integrate protocol knowledge, real-world feasibility, and treatment heterogeneity to generate clinically interpretable eligibility strategies for future trials. These optimized subgroups are hypothesis-generating and require independent prospective validation.

# 1. Introduction

Alzheimer’s disease (AD) is a progressive neurodegenerative disorder and a leading cause of dementia in older adults, creating an increasing clinical and public health burden [1]. Although disease-modifying therapies are emerging, symptomatic treatments remain an important component of routine AD care. Cholinesterase inhibitors, including donepezil, rivastigmine, and galantamine, are widely used in mild-to-moderate AD, while memantine is commonly used at more advanced stages [2]. In clinical practice, however, treatment is not static. Patients may discontinue or switch cholinesterase inhibitors because of inadequate response, adverse effects, adherence difficulties, or disease progression. Determining which patients can transition safely and effectively between therapies is therefore an important clinical question, particularly because treatment interruption may risk clinical deterioration whereas overlapping cholinergic therapy may increase tolerability concerns. Previous studies have consequently examined whether patients can be switched directly between cholinesterase inhibitors without a prolonged washout period.

Switching between cholinesterase inhibitors is an important clinical consideration in Alzheimer’s disease because patients may require an alternative therapy when the initial treatment is inadequate or poorly tolerated [3]. Rivastigmine transdermal delivery provides an alternative to oral cholinesterase inhibitor therapy and has been associated with improved gastrointestinal tolerability relative to oral rivastigmine formulations [4]. The US38 switching study (NCT00428389) addressed this clinical question by evaluating patients with mild-to-moderate AD receiving donepezil and comparing immediate switching to the rivastigmine transdermal patch with switching after a 7-day withdrawal period, followed by longer-term patch treatment [5-7]. US38 evaluated prespecified switching strategies within a defined trial population, whereas the present study extends this clinical question to heterogeneous real-world populations. By incorporating real-world treatment heterogeneity, our framework identifies clinically interpretable patient characteristics that can inform eligibility criteria for future trial design. Building on the clinical question addressed by US38, we use real-world evidence to further investigate heterogeneity in outcomes associated with switching between donepezil and rivastigmine across a broader clinical population. Our agentic AI framework integrates the original trial protocol, clinical knowledge, cohort feasibility, and HTE evidence to identify clinically interpretable patient characteristics associated with differential outcomes and translate these findings into candidate eligibility strategies for future Alzheimer’s disease trials.

Real-world data provide an opportunity to evaluate how clinical trial protocols translate into routine care [8], while target trial emulation offers a structured framework for specifying eligibility criteria, treatment strategies, time zero, follow-up, outcomes, and analytic comparisons using observational data [9, 10]. Conventional emulation generally treats the trial protocol as a fixed design, whereas agentic AI can extend this process by coordinating trial protocols, external clinical knowledge, automated information retrieval, real-world cohort generation, and statistical models [11-13]. Within eligibility-criteria optimization, such a framework can distinguish criteria that are essential for defining the target population or protecting patient safety from those better handled as analytical confounders or operational considerations [9, 14, 15], while using observed treatment-outcome heterogeneity to identify candidate patient characteristics for further eligibility refinement [16, 17]. This creates a closed-loop process in which real-world evidence informs both trial emulation and future trial design.

In this study, we developed an agentic AI framework that uses real-world evidence to refine clinical trial eligibility criteria while preserving the clinical intent of the original trial. Using US38 as the clinical context and longitudinal Mayo Clinic Cloud data, we represented routine Alzheimer’s disease treatment as observable medication trajectories, including continued donepezil use, switching from donepezil to rivastigmine, and rivastigmine use. The framework integrates trial-protocol interpretation, clinical knowledge, real-world cohort feasibility, and heterogeneous treatment-effect evidence to distinguish essential eligibility requirements from criteria that may be better handled as confounders or operational considerations, and to identify clinically interpretable patient characteristics associated with differential treatment outcomes. In the overall matched analyses, neither rivastigmine-related treatment strategy showed a statistically significant difference in 25-week adverse-event hazard relative to donepezil-only treatment; however, eligibility optimization identified subgroups with directionally opposite adverse-event patterns, including populations with lower and higher hazards under rivastigmine-related treatment. These findings show how agentic AI can use real-world treatment heterogeneity not only to evaluate existing trial criteria but also to generate clinically interpretable patient-selection strategies that may support more targeted evaluation of donepezil-to-rivastigmine switching in future Alzheimer’s disease trials.

| Heading | Summary |
| --- | --- |
| **Problem or Issue** | Eligibility criteria developed for randomized clinical trials can substantially restrict patient availability when applied to real-world electronic health record data, while population-level analyses may obscure clinically important heterogeneity in treatment outcomes. |
| **What is Already Known** | Real-world data and target trial emulation can assess trial feasibility and generalizability, and heterogeneous treatment-effect methods can identify variation in treatment response. Existing approaches, however, generally treat eligibility criteria as fixed or optimize them outside an integrated agentic workflow. |
| **What this Paper Adds** | We present an agentic AI framework that integrates protocol knowledge, clinical reasoning, real-world cohort feasibility, and |
| | heterogeneous treatment-effect evidence to generate clinically interpretable candidate eligibility strategies. In Alzheimer's disease treatment switching, optimization identified subgroups with directionally distinct adverse-event hazards despite nonsignificant overall comparisons. |
| **Who would benefit from the new knowledge in this paper** | Clinical trial designers, biomedical informaticians, clinicians, and real-world evidence researchers seeking transparent, data-informed approaches to patient selection and safety evaluation. |

## 2. Related Work

Real-world data (RWD) have increasingly been used to evaluate and refine clinical trial design. Target trial emulation provides a formal framework for specifying eligibility criteria, treatment strategies, time zero, follow-up, and outcomes using observational data [9, 10]. Beyond emulation, RWD can inform trial optimization by evaluating how eligibility criteria affect patient availability and representativeness. Liu et al. used real-world oncology data and artificial intelligence to assess the impact of relaxing individual eligibility criteria [14], while the GIST framework quantified how restrictive eligibility criteria influence study generalizability [15]. These studies demonstrate the value of empirical population data for refining trial eligibility, but primarily focus on criterion relaxation or representativeness rather than incorporating treatment-outcome heterogeneity into an iterative optimization process.

Computational methods have further expanded the ability to support trial design and eligibility assessment. Criteria2Query translated free-text eligibility criteria into executable cohort queries [18], while AutoCriteria and related machine-learning and natural-language-processing approaches automated eligibility-criteria extraction and structuring [19, 20]. LLM-based systems have also supported patient-trial matching and protocol interpretation, including TrialGPT [21], zero-shot patient matching using longitudinal clinical records [22], and LLM-based clustering and summarization of eligibility criteria for protocol design [23]. More recently, EmulatRx introduced an agentic framework combining real-world data analysis with iterative multi-agent reasoning for clinical trial design [24]. These approaches provide important capabilities for interpreting and operationalizing trial information, but generally do not use observed treatment heterogeneity to directly optimize eligibility criteria.

Heterogeneous treatment-effect (HTE) estimation provides a complementary foundation for outcome-informed trial optimization. Meta-learners and causal-forest methods can identify variation in treatment effects across patient characteristics [16, 17], and our prior work showed that EHR-derived HTE estimates can be translated into interpretable patient-selection rules for clinical trial protocol optimization [25]. Building on these directions, the present study integrates HTE evidence with protocol knowledge, real-world cohort feasibility, and agentic reasoning to determine how patient characteristics should function within eligibility design and to generate clinically interpretable candidate eligibility strategies.

# 3. Methods

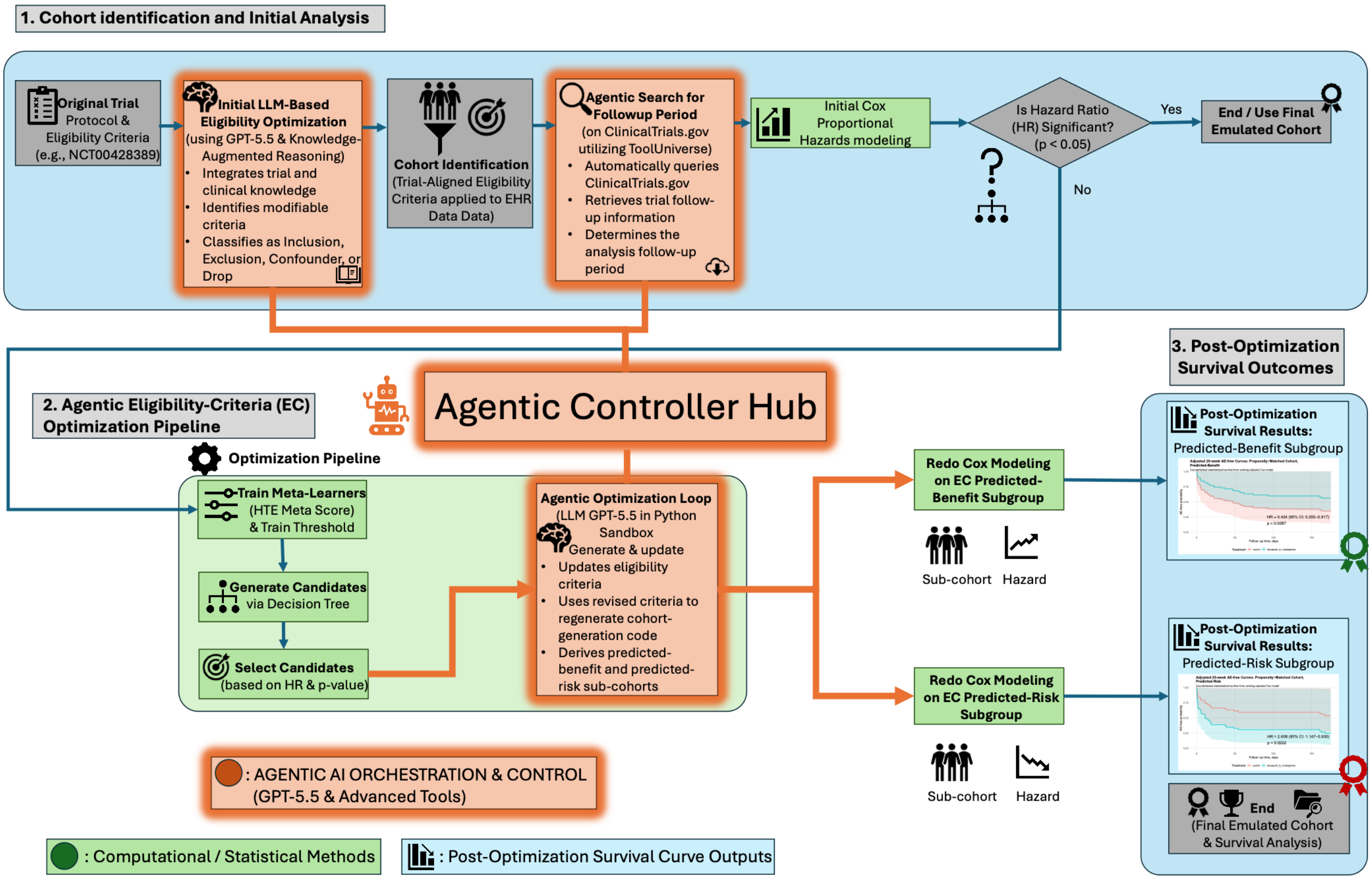

Figure 1. Agentic AI framework for real-world-informed eligibility-criteria optimization. The framework uses US38 as the reference trial and Mayo Clinic Cloud data as the real-world evaluation environment. Trial information and eligibility criteria are interpreted using knowledge-augmented agentic reasoning and classified as strict inclusion, strict exclusion, confounder, or operational/drop criteria. Trial-aligned criteria are applied to construct the initial real-world cohort, followed by adjusted Cox proportional hazards analysis. When the overall comparison is not statistically significant, the agentic optimization pipeline integrates meta-learning, decision-tree–derived candidate characteristics, clinical knowledge, and iterative cohort evaluation to identify revised eligibility criteria and predicted-benefit and predicted-risk subgroups. These subgroups are then re-evaluated using matching and adjusted Cox models. Comparisons that are already statistically significant in the overall analysis do not undergo further eligibility-criteria optimization. The agentic controller coordinates data analysis, candidate generation, optimization, and post-optimization evaluation throughout the workflow.

As shown in Figure 1, we developed an agentic AI–driven framework that uses real-world evidence as an empirical feedback mechanism for eligibility-criteria optimization. The workflow consisted of five interconnected components: (1) reference-trial interpretation and real-world protocol adaptation; (2) agentic clinical knowledge acquisition and eligibility-criteria interpretation; (3) construction and evaluation of trial-aligned real-world cohorts; (4) outcome-informed eligibility optimization and subgroup identification; and (5) post-optimization statistical evaluation. US38 served as the reference trial, and longitudinal Mayo Clinic Cloud data provided the real-world evaluation environment.

## 3.1. Agentic AI–based eligibility-criteria optimization

### 3.1.1. Agentic knowledge acquisition and protocol interpretation

The agentic AI framework first assembled the information required to interpret the reference trial and its eligibility criteria. Inputs included the original US38 eligibility criteria, trial design and treatment context, external clinical knowledge relevant to Alzheimer’s disease and cholinesterase inhibitor therapy, and real-world feasibility information derived from MCC cohort construction. Tool-based retrieval was used to obtain structured trial information, including protocol characteristics and follow-up definitions, while knowledge-augmented language-model reasoning integrated these sources into a unified trial context.

External clinical knowledge was retrieved for topics relevant to Alzheimer’s disease treatment, donepezil, rivastigmine, transdermal therapy, medication switching, safety, tolerability, and patient selection. Additional AI-generated reference information was produced through ToolUniverse to provide complementary contextual evidence. These information sources were supplied to the eligibility-criteria reasoning agent together with the original protocol.

### 3.1.2. Functional classification of eligibility criteria

We adopted the eligibility-criteria reasoning method developed in our prior work [26]. The eligibility-criteria reasoning agent evaluated each original criterion according to its clinical purpose, safety relevance, real-world observability, and potential role in statistical analysis. Each criterion was assigned to one of four functional categories: strict inclusion, strict exclusion, confounder, or operational/drop.

Strict inclusion criteria represented characteristics required to define the target patient population. Strict exclusion criteria represented conditions for which exclusion remained clinically necessary, particularly because of patient-safety considerations. Confounders represented characteristics that could influence treatment selection or outcomes but did not necessarily require exclusion; these variables were retained for statistical adjustment. Operational/drop criteria represented protocol requirements that primarily reflected controlled-trial logistics or could not be reliably operationalized from structured real-world data.

The resulting classification defined a clinically constrained eligibility space within which subsequent data-driven optimization was performed. Candidate changes generated by statistical models were therefore interpreted in the context of the clinical function of each criterion rather than applied as unconstrained data-driven filters.

### 3.1.3. Overall outcome evaluation

Trial-aligned cohorts were evaluated using adjusted Cox proportional hazards models. These initial analyses served two purposes: to characterize treatment-associated outcomes under the reference eligibility criteria and to provide empirical feedback to the optimization framework. Cohort size and feasibility, treatment-effect estimates, confidence intervals, and evidence of outcome heterogeneity were incorporated into the subsequent optimization process.

Importantly, statistical significance alone was not interpreted as evidence that an eligibility definition was optimal. Optimization considered the direction and magnitude of treatment associations together with cohort feasibility, statistical uncertainty, clinical interpretability, and consistency with the functional classification of the eligibility criteria.

### 3.1.4. HTE Optimization Agent and agentic eligibility refinement

This study was designed as a back-to-back extension of our prior work on HTE-based clinical trial optimization [25]. The underlying heterogeneous treatment-effect estimation and decision-tree–based rule discovery methods were adopted from these prior studies rather than newly developed in the present work. The methodological innovation here is to agenticize this established analytical workflow by embedding it within an agentic AI framework that coordinates statistical evidence with trial-protocol information, clinical knowledge, real-world cohort feasibility, and functional interpretations of eligibility criteria.

Building on our previously developed HTE-based trial-optimization framework, Optimizing Clinical Trial Protocols Using EHR-Derived Heterogeneous Treatment Effects, we used heterogeneous treatment-effect estimation to move beyond population-average treatment comparisons and identify patient populations with potentially different treatment-associated outcomes. In that framework, patient-level HTEs were estimated using Meta learner [16], and decision-tree–based thresholding was used to separate low-HTE and high-HTE regions representing predicted-benefit and predicted-risk populations [25]. The prior HTE framework further translated these model-derived treatment-response patterns into clinically interpretable eligibility rules by using decision-tree paths based on baseline patient characteristics and combining qualifying paths when appropriate [25].

The present study extends this HTE methodology by embedding it within an agentic AI framework for iterative eligibility-criteria optimization. Rather than treating HTE estimation and decision-tree rule discovery as a standalone analytical pipeline, the agentic framework coordinates these statistical outputs with the original trial protocol, retrieved clinical knowledge, real-world cohort feasibility, functional classifications of eligibility criteria, and clinical expert review. HTE-derived candidate characteristics are returned to the agentic controller as empirical evidence, which is evaluated in the context of the intended trial population and existing clinical constraints before being translated into revised eligibility definitions. Thus, HTE analysis provides the data-driven evidence for treatment heterogeneity, whereas the agentic AI layer determines how that evidence can be incorporated into clinically interpretable and trial-relevant eligibility strategies.

For outcomes requiring further eligibility optimization, heterogeneous treatment effects (HTEs) were estimated using a Meta learner, following our previously developed HTE framework. For patient $i$, the learner estimated the treatment effect as the difference between predicted outcomes under rivastigmine-only treatment and donepezil-only treatment: $\hat{\tau}_i = \hat{\mu}(X_i, 1) - \hat{\mu}(X_i, 0)$, where $X_i$ denotes baseline patient characteristics. Lower HTE values represented more favorable treatment-associated outcomes, whereas higher values represented less favorable outcomes.

A decision-tree procedure was then used to translate continuous HTE estimates into clinically interpretable candidate subgroups. Patients below the learned threshold were assigned to a predicted-benefit region and those above the threshold to a predicted-risk region. Decision-tree paths based on baseline clinical characteristics were used to approximate these HTE-defined regions, and multiple qualifying paths could be combined using OR logic to construct candidate optimized cohorts. Candidate cohorts were evaluated according to subgroup overlap, cohort size, treatment balance, event availability, propensity-score matching, and adjusted Cox models.

The resulting candidate rules and statistical evidence were returned to the agentic controller together with the original eligibility criteria, clinical knowledge, criterion classifications, and real-world feasibility information. The agentic controller evaluated the clinical interpretability and trial relevance of the candidate modifications and translated accepted rules into revised cohort definitions for re-evaluation in the real-world data.

### 3.1.5. Post-optimization subgroup evaluation

Post-optimization subgroup discovery was performed for both rivastigmine-related treatment strategies when the overall matched analysis did not already provide a sufficiently clear treatment-associated signal. For 25-week adverse events, subgroup optimization was conducted separately for the donepezil-to-rivastigmine switching cohort and the rivastigmine-only cohort because neither treatment strategy showed a statistically significant difference from its respective matched donepezil-only comparator in the overall analysis.

The optimization framework generated predicted-benefit and predicted-risk subgroups based on heterogeneous treatment-associated outcome patterns. Revised eligibility rules were applied to define these subpopulations, followed by propensity-score matching and Cox proportional hazards modeling against the corresponding matched donepezil-only comparator. This approach identified subgroups with directionally distinct treatment-associated outcomes, including lower hazards in predicted-benefit populations and higher hazards in predicted-risk populations for adverse events.

## 3.2. Outcome definition and follow-up

Adverse events were analyzed as the primary clinical outcome to evaluate treatment-associated safety and tolerability after treatment-arm assignment. This focus was consistent with the main objective of US38, which evaluated the safety and tolerability of transitioning patients with Alzheimer’s disease from donepezil to rivastigmine transdermal therapy. In the real-world emulation, adverse-event outcomes were therefore used to assess whether the adapted medication-use strategies were associated with differences in short- to intermediate-term treatment tolerability.

The adverse-event follow-up window was defined as 25 weeks, corresponding to the extension phase of the reference trial. Using the same follow-up duration preserved alignment with the original study design while allowing adverse events to be evaluated within routine clinical data. Patients were followed from the treatment index date until the first qualifying adverse event or the end of the 25-week observation window, according to the prespecified adverse-event definition.

# 4. Results

## 4.1. Real-world protocol adaptation and initial cohort feasibility

A real-world cohort of patients with Alzheimer’s disease was identified from Mayo Clinic Cloud data and assigned to three medication-use groups: donepezil only, donepezil-to-rivastigmine switching, and rivastigmine only. Before applying trial-aligned inclusion and exclusion criteria, the donepezil-only group included 7,605 patients, the donepezil-to-rivastigmine switching group included 53 patients, and the rivastigmine-only group included 379 patients. After applying the eligibility criteria adapted from US38, the cohort size was reduced to 3,089 patients in the donepezil-only group, 25 patients in the donepezil-to-rivastigmine group, and 213 patients in the rivastigmine-only group. These reductions show that although the reference trial criteria could be operationalized in real-world data, they substantially restricted the eligible population across all treatment arms. Baseline characteristics were summarized in Table 1. Overall, the emulated cohort showed comparable key demographic patterns to the reference trial, particularly in age distribution and sex balance.

Application of the trial eligibility criteria reduced the donepezil-only group from 7,605 to 3,089 patients, corresponding to approximately 40.6% of the original group remaining eligible. The donepezil-to-rivastigmine switching group decreased from 53 to 25 patients, with approximately 47.2% remaining eligible. The rivastigmine-only group decreased from 379 to 213 patients, with approximately 56.2% remaining eligible. The largest absolute reduction occurred in the donepezil-only group, while the switching group remained the smallest treatment arm after filtering. This pattern highlights the challenge of identifying trial-compatible medication-switching cohorts in routine clinical data.

Table 2 compares the baseline characteristics of the MCC emulated cohort with those reported in the US38 trial. The MCC cohort was constructed from real-world clinical data and included multiple treatment patterns, while the trial population mainly reflected patients who switched from donepezil to rivastigmine. Overall, the two cohorts were generally comparable in age and sex distribution, suggesting reasonable demographic similarity between the emulated cohort and the original trial population. In addition, the MCC cohort provided broader clinical information, including baseline comorbidities and concomitant medication use, which helped characterize the real-world study population in greater detail. Characteristics that were not available from the trial report were marked as N/A, and rows with no observed patients were removed to make the table clearer and more interpretable.

Table 1. Cohort Characteristics of Different Arms of Trial US38 on Mayo Database.

| | Control: donepezil only | Treatment arm 1: donepezil → rivastigmine | Treatment arm 2: rivastigmine only |
| --- | --- | --- | --- |
| All | 7605 | 53 | 379 |
| Apply Inclusion, Exclusion | 3,089 | 25 | 213 |

Table 2. Baseline demographic, treatment-arm, and clinical characteristics of the MCC emulated cohort compared with the US38 trial population. Rows with no observed patients were removed, and unavailable or non-applicable trial characteristics are marked as N/A.

| Subgroup / Characteristic | MC | NCT00428389 Trial |
| --- | --- | --- |
| Total cohort size | 3,327 | 261 |
| Control: donepezil only | 3,089 (92.8%) | N/A |
| Treatment arm 1: donepezil → rivastigmine | 25 (0.8%) | 261 (100%) |
| Treatment arm 2: rivastigmine only | 213 (6.4%) | N/A |
| Age, years | 80.1 ± 7.96 | 77.3 ± 8.04 |
| Gender: Male | 1,316 (39.6%) | 110 (42.1%) |
| Gender: Female | 2,011 (60.4%) | 151 (57.9%) |
| Race: White | 3,166 (95.2%) | N/A |
| Race: Other | 127 (3.8%) | N/A |
| Race: Unknown | 34 (1.0%) | N/A |
| Alzheimer’s disease diagnosis | 3,327 (100%) | 261 (100%) |
| Recent cerebrovascular disease | 3,277 (98.5%) | N/A |
| Recent myocardial infarction | 281 (8.4%) | N/A |
| Peptic ulcer / gastrointestinal risk | 243 (7.3%) | N/A |
| Urinary obstruction | 509 (15.3%) | N/A |
| Malignancy within 5 years | 1,985 (59.7%) | N/A |
| Current urinary tract infection | 2,071 (62.2%) | N/A |
| Baseline memantine use | 861 (25.9%) | Continued if previously used |
| Memantine prior to index date | 861 (25.9%) | N/A |
| Concomitant memantine during 25-week follow-up | 1,063 (32.0%) | Allowed / continued |

## 4.2. Initial real-world outcome evaluation

As shown in Figure 2, no statistically significant differences in 25-week adverse-event risk were observed between either rivastigmine-related treatment group and its respective propensity-matched donepezil-only comparator. In the donepezil-to-rivastigmine switching comparison, the hazard ratio was 1.014 (95% CI, 0.572–1.800; $p = 0.9613$), indicating no evidence of a treatment-associated difference in adverse-event risk. Similarly, the rivastigmine-only group had a hazard ratio of 1.068 (95% CI, 0.848–1.345; $p = 0.5777$), with the confidence interval including 1.0. Consistent with these estimates, the adjusted adverse-event–free curves remained closely aligned throughout the 25-week follow-up period in both comparisons.

Supplementary Figure 1 presents the adjusted Cox proportional hazards models for 25-week adverse events in the propensity-matched emulated cohorts. After adjustment for baseline demographic and clinical covariates, neither rivastigmine-based treatment strategy was significantly associated with adverse-event risk relative to its respective matched donepezil-only comparator. In the donepezil-to-rivastigmine switching cohort, the adjusted hazard ratio was 1.014 (95% CI, 0.572–1.800; $p = 0.9613$), indicating no evidence of a treatment-associated difference in adverse-event hazard. Similarly, in the rivastigmine-only cohort, the adjusted hazard ratio was 1.068 (95% CI, 0.848–1.345; $p = 0.5777$). Overall, the multivariable Cox analyses were consistent with the adjusted adverse-event–free curves, showing no statistically significant treatment-associated difference in 25-week adverse-event risk for either rivastigmine-related treatment strategy.

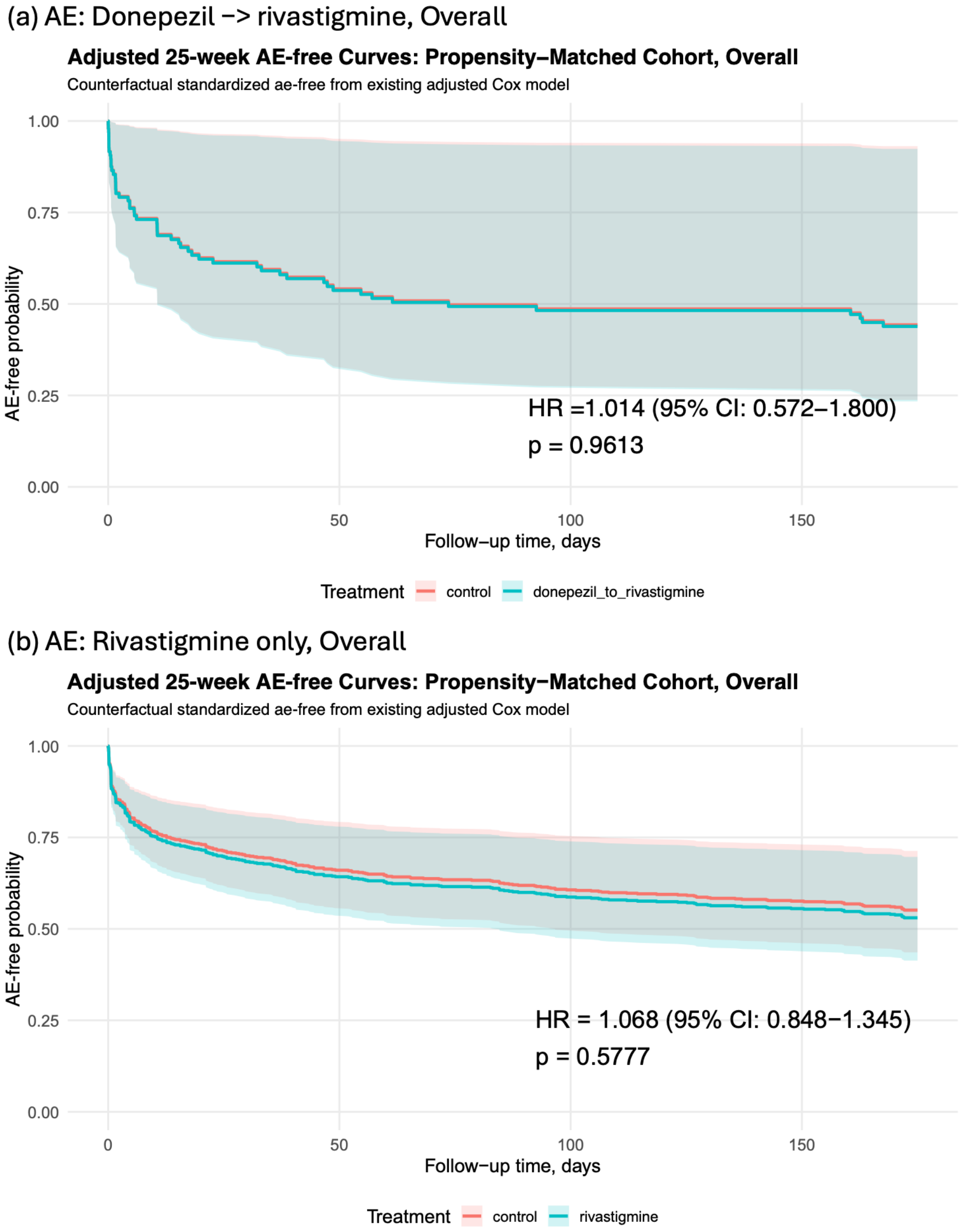

Figure 2. Adjusted 25-week adverse-event–free curves in the overall propensity-matched cohorts. Adjusted adverse-event–free probabilities are shown for two separate pairwise comparisons: (a) patients who switched from donepezil to rivastigmine versus their matched donepezil-only controls and (b) rivastigmine-only patients versus their matched donepezil-only controls. Curves represent counterfactual standardized adverse-event–free probabilities derived from the adjusted Cox proportional hazards models, with shaded regions indicating 95% confidence intervals. In the donepezil-to-rivastigmine switching comparison, no significant difference in adverse-event hazard was observed relative to the matched donepezil-only control group (HR = 1.014, 95% CI: 0.572–1.800; $p = 0.9613$). Similarly, rivastigmine-only treatment was not significantly associated with adverse-event hazard compared with its matched donepezil-only control (HR = 1.068, 95% CI: 0.848–1.345; $p = 0.5777$). In both comparisons, the adjusted adverse-event–free curves remained closely aligned over the 25-week follow-up period, providing no evidence of a statistically significant treatment-associated difference in the overall cohorts.

## 4.3. Agentic AI–guided HTE-based eligibility optimization and subgroup identification

Post-optimization subgroup discovery was performed for the donepezil-to-rivastigmine switching cohort and the rivastigmine-only cohort using propensity-matched donepezil-only patients as the corresponding reference population. Separate optimization analyses were conducted for 25-week adverse-event outcomes in the treatment cohorts in the switching cohort. Accordingly, subgroup optimization was reserved for outcome–treatment comparisons in which additional heterogeneity analysis could provide further clinically interpretable stratification.

Following the HTE methodology established in our prior work, the predicted-benefit subgroup was anchored to the low-HTE region, representing patients whose estimated treatment effects were associated with lower adverse events under rivastigmine, whereas the predicted-risk subgroup was anchored to the high-HTE region, representing patients with less favorable treatment-associated outcomes. Decision-tree rule discovery was then used to approximate these HTE-defined populations using observable clinical characteristics. Individual tree paths represented combinations of baseline eligibility-related characteristics, and multiple qualifying paths could be combined using OR logic to construct candidate optimized cohorts. This approach follows the principle established in the HTE study of translating continuous treatment-effect estimates into clinically interpretable patient-selection rules rather than leaving HTE as a model-derived score [25].

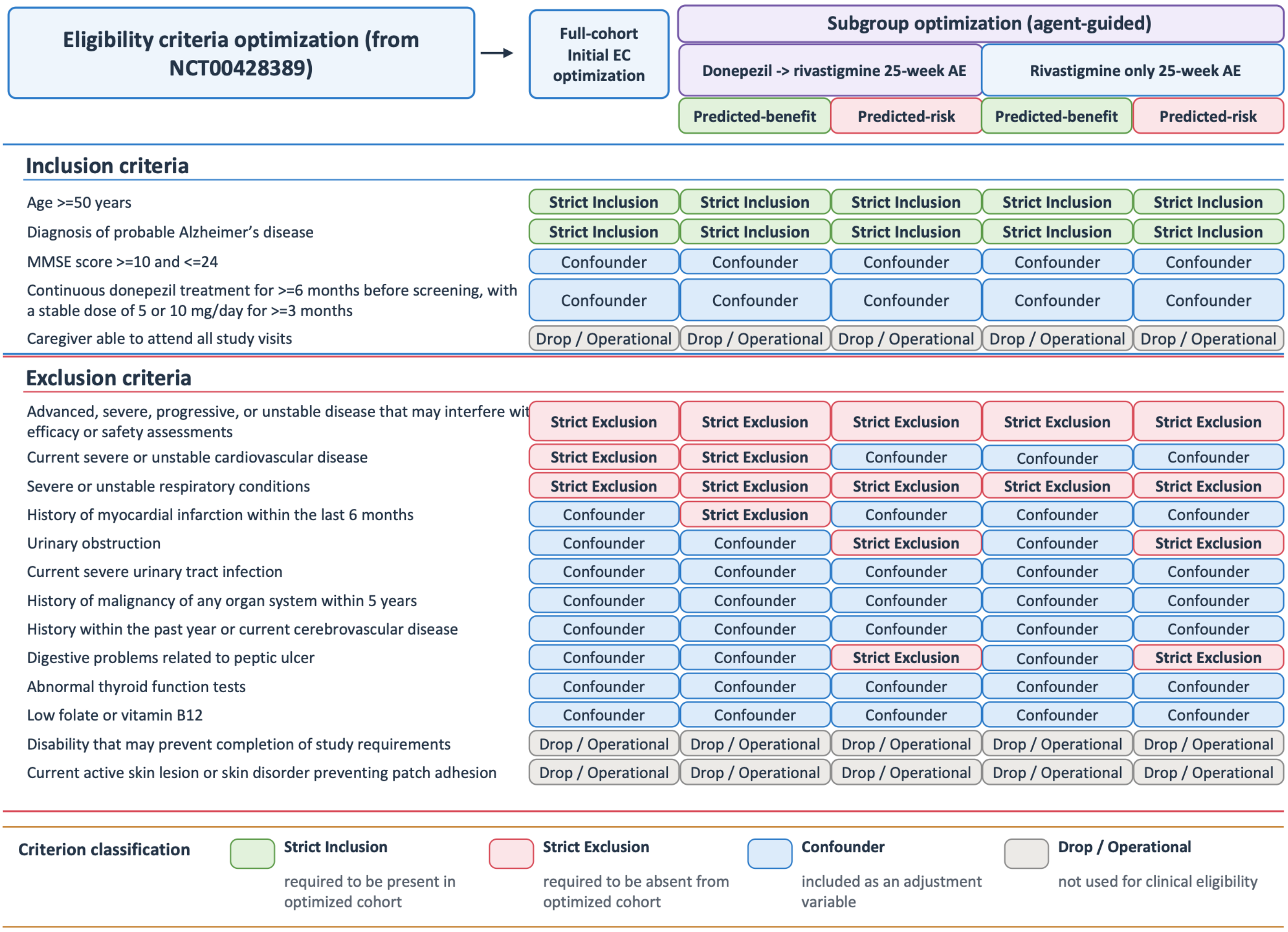

| Eligibility criteria optimization (from NCT00428389) → | Full-cohort Initial EC optimization | Subgroup optimization (agent-guided) | | | |
|---|---|---|---|---|---|
| | | Donepezil -> rivastigmine 25-week AE | | Rivastigmine only 25-week AE | |
| | | Predicted-benefit | Predicted-risk | Predicted-benefit | Predicted-risk |
| **Inclusion criteria** | | | | | |
| Age >=50 years | **Strict Inclusion** | **Strict Inclusion** | **Strict Inclusion** | **Strict Inclusion** | **Strict Inclusion** |
| Diagnosis of probable Alzheimer’s disease | **Strict Inclusion** | **Strict Inclusion** | **Strict Inclusion** | **Strict Inclusion** | **Strict Inclusion** |
| MMSE score >=10 and <=24 | Confounder | Confounder | Confounder | Confounder | Confounder |
| Continuous donepezil treatment for >=6 months before screening, with a stable dose of 5 or 10 mg/day for >=3 months | Confounder | Confounder | Confounder | Confounder | Confounder |
| Caregiver able to attend all study visits | Drop / Operational | Drop / Operational | Drop / Operational | Drop / Operational | Drop / Operational |
| **Exclusion criteria** | | | | | |
| Advanced, severe, progressive, or unstable disease that may interfere wit efficacy or safety assessments | **Strict Exclusion** | **Strict Exclusion** | **Strict Exclusion** | **Strict Exclusion** | **Strict Exclusion** |
| Current severe or unstable cardiovascular disease | **Strict Exclusion** | **Strict Exclusion** | Confounder | Confounder | Confounder |
| Severe or unstable respiratory conditions | **Strict Exclusion** | **Strict Exclusion** | **Strict Exclusion** | **Strict Exclusion** | **Strict Exclusion** |
| History of myocardial infarction within the last 6 months | Confounder | **Strict Exclusion** | Confounder | Confounder | Confounder |
| Urinary obstruction | Confounder | Confounder | **Strict Exclusion** | Confounder | **Strict Exclusion** |
| Current severe urinary tract infection | Confounder | Confounder | Confounder | Confounder | Confounder |
| History of malignancy of any organ system within 5 years | Confounder | Confounder | Confounder | Confounder | Confounder |
| History within the past year or current cerebrovascular disease | Confounder | Confounder | Confounder | Confounder | Confounder |
| Digestive problems related to peptic ulcer | Confounder | Confounder | **Strict Exclusion** | Confounder | **Strict Exclusion** |
| Abnormal thyroid function tests | Confounder | Confounder | Confounder | Confounder | Confounder |
| Low folate or vitamin B12 | Confounder | Confounder | Confounder | Confounder | Confounder |
| Disability that may prevent completion of study requirements | Drop / Operational | Drop / Operational | Drop / Operational | Drop / Operational | Drop / Operational |
| Current active skin lesion or skin disorder preventing patch adhesion | Drop / Operational | Drop / Operational | Drop / Operational | Drop / Operational | Drop / Operational |

Figure 3. Agentic AI–guided HTE-based eligibility optimization for US38. The figure summarizes the HTE-based optimized eligibility-criteria categories produced by the agentic AI framework. Original trial inclusion and exclusion criteria are mapped to optimized categories, including strict inclusion, strict exclusion, confounder, and drop/operational criteria, to support real-world feasibility and clinical interpretability for future Alzheimer’s disease trial design.

Figure 3 shows how this HTE evidence was incorporated by the agentic AI framework into revised eligibility structures. Core criteria required to define the Alzheimer’s disease population or maintain clinical safety were preserved, while selected HTE-informed characteristics were incorporated as subgroup-defining components and other variables remained analytical confounders or operational considerations. In this way, the present framework advances beyond HTE-based subgroup discovery alone: the objective is not simply to identify patients with different predicted responses, but to use those empirical patterns, together with protocol knowledge and clinical reasoning, to inform how future eligibility criteria could be structured. The resulting predicted-benefit and predicted-risk definitions therefore represent agentically optimized eligibility strategies informed by HTE evidence, rather than HTE subgroups generated solely by a statistical model.

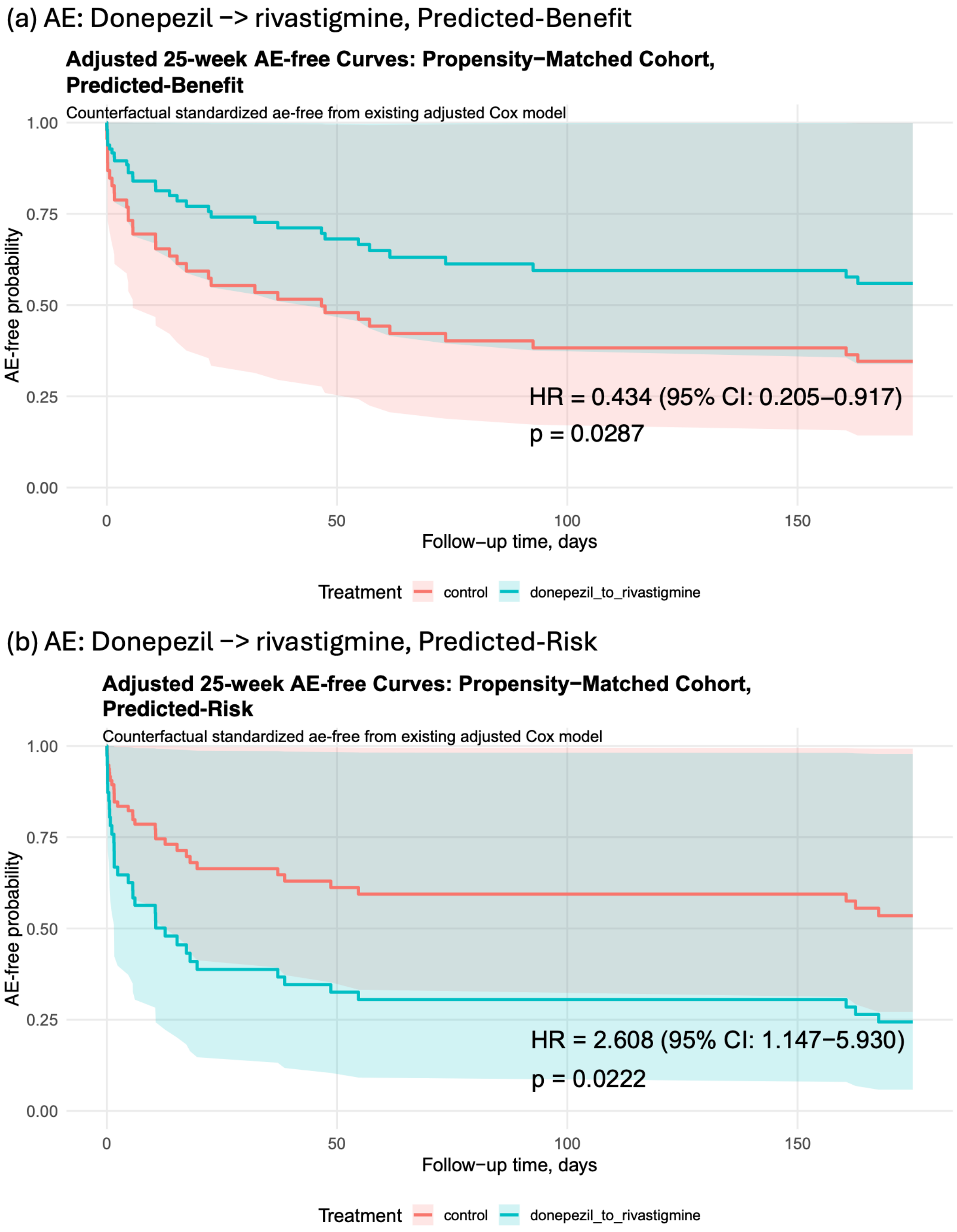

Figure 4. Adjusted 25-week adverse-event–free curves in the optimized donepezil-to-rivastigmine switching subgroups. Adjusted adverse-event–free probabilities are shown for the predicted-benefit and predicted-risk subgroups identified through the eligibility-criteria optimization framework, with each switching subgroup compared with its respective propensity-matched donepezil-only control. Curves represent counterfactual standardized adverse-event–free probabilities derived from the adjusted Cox proportional hazards models, with shaded regions indicating 95% confidence intervals. In the predicted-benefit subgroup, donepezil-to-rivastigmine switching was associated with a significantly lower adverse-event hazard than the matched donepezil-only comparator (HR = 0.434, 95% CI: 0.205–0.917; $p = 0.0287$). In contrast, the predicted-risk subgroup showed a significantly higher adverse-event hazard with switching (HR = 2.608, 95% CI: 1.147–5.930; $p = 0.0222$). These results demonstrate that eligibility optimization identified switching subgroups with directionally opposite treatment-associated adverse-event patterns that were not evident in the overall cohort.

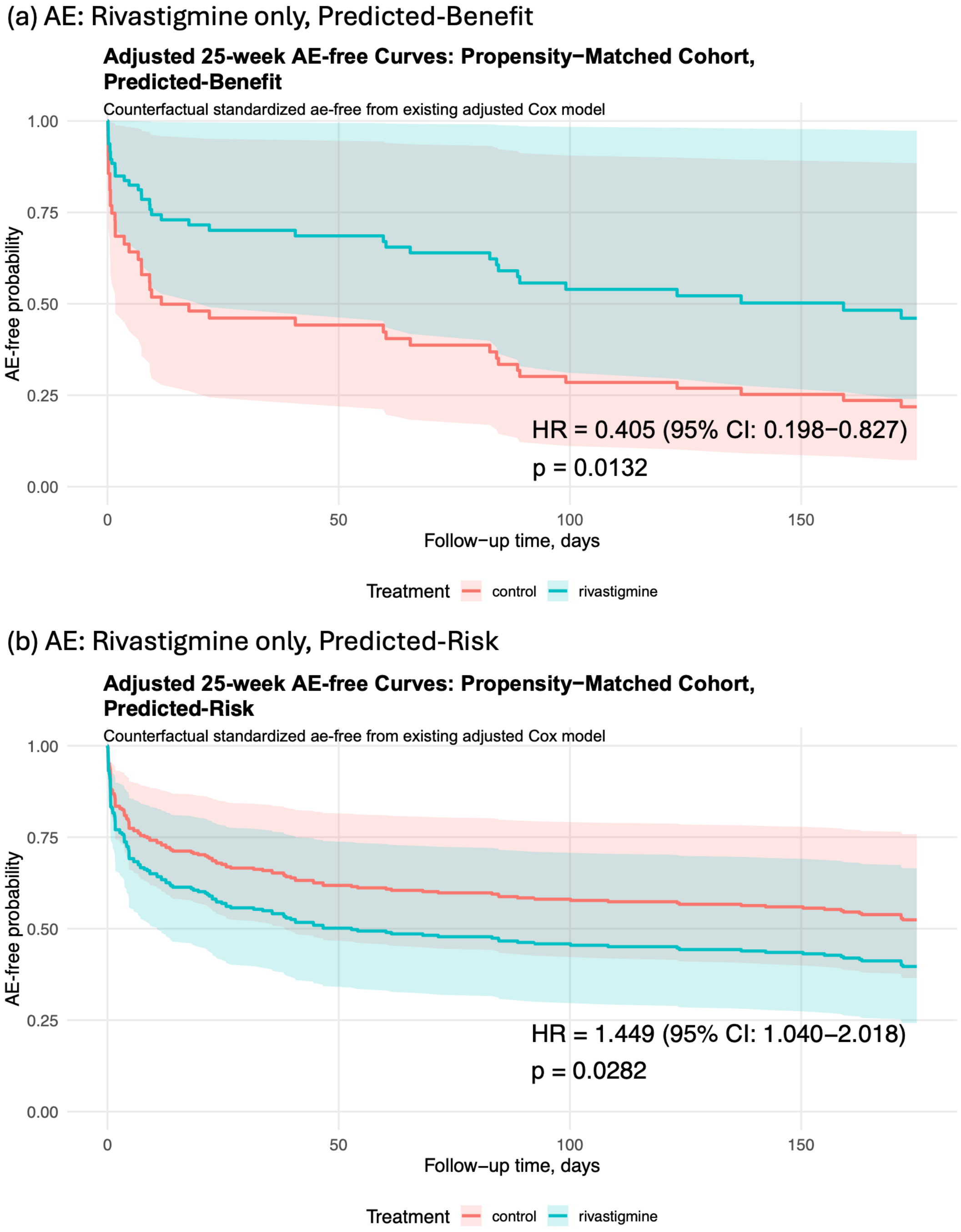

Figure 5. Adjusted 25-week adverse-event–free curves in the optimized rivastigmine-only subgroups. Adjusted adverse-event–free probabilities are shown for the predicted-benefit and predicted-risk subgroups identified through the eligibility-criteria optimization framework, with each rivastigmine-only subgroup compared with its respective propensity-matched donepezil-only control. Curves represent counterfactual standardized adverse-event–free probabilities derived from the adjusted Cox proportional hazards models, with shaded regions indicating 95% confidence intervals. In the predicted-benefit subgroup, rivastigmine-only treatment was associated with a significantly lower adverse-event hazard than the matched donepezil-only comparator (HR = 0.405, 95% CI: 0.198–0.827; $p = 0.0132$). In contrast, the predicted-risk subgroup showed a significantly higher adverse-event hazard with rivastigmine-only treatment (HR = 1.449, 95% CI: 1.040–2.018; $p = 0.0282$). These findings demonstrate that eligibility optimization identified rivastigmine-only populations with opposing treatment-associated adverse-event patterns that were not evident in the overall cohort.

As shown in Figure 4, eligibility-criteria optimization identified directionally distinct 25-week adverse-event associations within the donepezil-to-rivastigmine switching cohort. In the predicted-benefit subgroup, switching was associated with a significantly lower adverse-event hazard than the propensity-matched donepezil-only comparator (HR = 0.434, 95% CI: 0.205–0.917; $p = 0.0287$). In contrast, the predicted-risk subgroup showed a significantly higher adverse-event hazard relative to its matched donepezil-only comparator (HR = 2.608, 95% CI: 1.147–5.930; $p = 0.0222$). Consistent with these estimates, the adjusted adverse-event–free curves showed greater event-free probability in the switching group within the predicted-benefit subgroup and lower event-free probability within the predicted-risk subgroup. These findings suggest that the optimization framework identified clinically interpretable switching populations with opposing treatment-associated adverse-event patterns that were not apparent in the overall cohort.

Figure 5 shows that eligibility-criteria optimization identified directionally distinct 25-week adverse-event associations within the rivastigmine-only cohort. In the predicted-benefit subgroup, rivastigmine-only treatment was associated with a significantly lower adverse-event hazard than the propensity-matched donepezil-only comparator (HR = 0.405, 95% CI: 0.198–0.827; $p = 0.0132$). In contrast, the predicted-risk subgroup showed a significantly higher adverse-event hazard relative to its matched donepezil-only comparator (HR = 1.449, 95% CI: 1.040–2.018; $p = 0.0282$). Consistent with these estimates, the adjusted adverse-event–free curves showed higher event-free probability with rivastigmine in the predicted-benefit subgroup and lower event-free probability in the predicted-risk subgroup. Together, Figures 4 and 5 demonstrate that subgroup optimization identified treatment-specific predicted-benefit and predicted-risk populations with opposing adverse-event patterns that were not apparent in the overall matched analyses.

The Cox proportional hazards models for the optimized subgroups are presented in Supplementary Figures 2 and 3. Cross-outcome analyses evaluating mortality within subgroups defined by AE outcome are shown in Supplementary Figures 4 and 5. Additional sensitivity analyses using the complete adverse-event definition are presented in Supplementary Figures 6–10. The focused and complete adverse-event definitions are summarized in Supplementary Table 1. The focused adverse-event definition was developed by the physician co-author to capture clinically relevant events, whereas the complete definition was derived from the adverse-event criteria reported in the original trial and its associated publication.

## 5. Discussion

This study demonstrates an agentic AI framework that uses real-world evidence as feedback for clinical-trial eligibility optimization. Rather than treating trial emulation as the final objective, the framework integrates protocol interpretation, clinical knowledge, cohort feasibility, and statistical learning to evaluate how trial eligibility criteria translate into routine-care populations and to generate revised, clinically interpretable eligibility strategies. For 25-week adverse events, neither rivastigmine-related treatment strategy showed a significant difference from its matched donepezil-only comparator in the overall analyses; optimization identified predicted-benefit subgroups with lower adverse-event hazards and predicted-risk subgroups with higher adverse-event hazards.

This study has several limitations. First, US38 was used as a clinical reference rather than strictly replicated because its immediate- and delayed-switch treatment strategies could not be reliably reconstructed from routine EHR data. The adapted medication-use cohorts therefore represent clinically related real-world treatment patterns rather than randomized treatment assignments. Second, the donepezil-to-rivastigmine switching cohort remained small after eligibility filtering, limiting statistical precision and precluding reliable post-optimization subgroup analysis within this population. Third, treatment assignment in observational data may be influenced by disease severity, prior intolerance, provider preference, adherence, clinical decline, and other factors that may not be fully captured in structured EHR data. Residual confounding may therefore remain despite matching and covariate adjustment.

The agentic optimization process introduces additional limitations. Candidate eligibility rules and predicted-benefit and predicted-risk subgroups were generated using information derived from the same real-world data environment in which post-optimization treatment associations were subsequently evaluated. The resulting effect estimates may therefore be affected by data-adaptive selection and should be considered exploratory. Independent external validation is required to determine whether the identified subgroup associations reproduce in other populations. In addition, the quality of agentic AI recommendations depends on the accuracy and completeness of retrieved clinical knowledge, protocol information, EHR phenotype definitions, statistical models, and language-model reasoning.

Outcome ascertainment also depended on routine clinical documentation and may be influenced by coding practices, health care utilization, and follow-up intensity. Finally, this study used MCC data from a single real-world data environment. Future work should evaluate the framework across independent health systems, additional Alzheimer’s disease trials, and prospectively specified optimization tasks.

## 6. Conclusion

We developed an agentic AI framework that uses real-world evidence to iteratively refine clinical trial eligibility criteria rather than treating trial emulation as a fixed end point. Using NCT00428389 as a reference Alzheimer’s disease trial, the framework integrated protocol interpretation, clinical knowledge, real-world cohort feasibility, heterogeneous treatment-effect modeling, and post-optimization statistical evaluation. Trial-aligned eligibility criteria substantially reduced the available real-world population, while outcome-guided optimization identified predicted-benefit and predicted-risk subgroups with directionally distinct adverse-event. These findings demonstrate the potential of agentic AI to convert real-world treatment heterogeneity into clinically interpretable candidate eligibility strategies for future trial design. Because the optimized subgroups were derived from observational data, the findings should be considered hypothesis-generating and require validation in independent datasets and prospective studies.

## Acknowledgments

This work is supported by a grant from NIH 1R01HL185686.

## Author Contributions

N.Z. conceptualized and supervised the whole study. N.Z. led and managed this project. X.L. contributed to data processing, emulation design, and experiment. S.V. created the Agentic AI modules in this study. S.F. and M.V. provided the domain expertise for the conduct of the emulation. N.Z. and X.L. composed the initial draft of the report, and all authors reviewed the manuscript. The final manuscript was approved by all authors.

## Competing Interests

The authors declare no competing interests.

## Data and Code Availability

This study involves analysis of de-identified Electronic Health Record (EHR) data via Mayo Clinic Cloud. Data shown and reported in this manuscript has been extracted from the EHR using an established protocol for data extraction, aimed at preserving patient privacy. The data has been determined to be de-identified pursuant to an expert’s evaluation, in accordance with the HIPAA Privacy Rule. Any data beyond what is reported in the manuscript, including but not limited to the raw EHR data, cannot be shared or released due to the parameters of the expert determination to maintain the data de-identification. Contact corresponding authors for additional details regarding Mayo Clinic Cloud.

## Declaration of generative AI and AI-assisted technologies in the manuscript preparation process

During the preparation of this work, the authors used GPT-5 (OpenAI), Claude AI (Anthropic), and ToolUniverse as components of the research framework for agent development, knowledge retrieval, and model-based reasoning. These generative AI and AI-assisted technologies were used solely for research and model development and were not used to write, rewrite, or edit the manuscript. All manuscript content, statistical analyses, interpretation of results, and conclusions were prepared and reviewed by the authors, who take full responsibility for the content of the published article.

# References

1. Association As. 2015 Alzheimer's disease facts and figures. Alzheimer's & Dementia. 2015;11(3):332-84.
2. Rabins PV. Guideline watch: practice guideline for the treatment of patients with Alzheimer’s disease and other dementias of late life. Arlington, VA: American Psychiatric Association Available online at http://www psych org/psych_pract/treatg/pg/prac_guide cfm Accessed March. 2004;3:2006.
3. Winblad B, Grossberg G, Frolich L, Farlow M, Zechner S, Nagel J, et al. IDEAL: a 6-month, double-blind, placebo-controlled study of the first skin patch for Alzheimer disease. Neurology. 2007;69(4_suppl_1):S14-S22.
4. Wentrup A, Oertel WH, Dodel R. Once-daily transdermal rivastigmine in the treatment of Alzheimer’s disease. Drug design, development and therapy. 2009:245-54.
5. Farlow MR, Alva G, Meng X, Olin JT. A 25-week, open-label trial investigating rivastigmine transdermal patches with concomitant memantine in mild-to-moderate Alzheimer’s disease: a post hoc analysis. Current medical research and opinion. 2010;26(2):263-9.
6. Sadowsky CH, Dengiz A, Meng X, Olin JT, Group US. Switching from oral donepezil to rivastigmine transdermal patch in Alzheimer’s disease: 20-week extension phase results. Prim Care Companion J Clin Psychiatry. 2010;12(5):e1-8.
7. Sadowsky C, Farlow M, Meng X, Olin J. Safety and tolerability of rivastigmine transdermal patch compared with rivastigmine capsules in patients switched from donepezil: data from three clinical trials. International journal of clinical practice. 2010;64(2):188-93.
8. Corrigan-Curay J, Sacks L, Woodcock J. Real-world evidence and real-world data for evaluating drug safety and effectiveness. Jama. 2018;320(9):867-8.
9. Hernán MA, Robins JM. Using big data to emulate a target trial when a randomized trial is not available. American journal of epidemiology. 2016;183(8):758-64.
10. Hubbard RA, Gatsonis CA, Hogan JW, Hunter DJ, Normand S, Troxel AB. Target trial emulation” for observational studies—potential and pitfalls. N Engl J Med. 2024;391(21):1975-7.
11. Yao S, Zhao J, Yu D, Du N, Shafran I, Narasimhan K, et al. React: Synergizing reasoning and acting in language models. arXiv preprint arXiv:221003629. 2022.
12. Schick T, Dwivedi-Yu J, Dessì R, Raileanu R, Lomeli M, Hambro E, et al. Toolformer: Language models can teach themselves to use tools. Advances in neural information processing systems. 2023;36:68539-51.
13. Wu Q, Bansal G, Zhang J, Wu Y, Li B, Zhu E, et al. Autogen: Enabling next-gen llm applications via multi-agent conversation, 2023. URL https://arxiv org/abs/230808155. 2023;2308.
14. Liu R, Rizzo S, Whipple S, Pal N, Pineda AL, Lu M, et al. Evaluating eligibility criteria of oncology trials using real-world data and AI. Nature. 2021;592(7855):629-33.
15. Sen A, Chakrabarti S, Goldstein A, Wang S, Ryan PB, Weng C. GIST 2.0: A scalable multi-trait metric for quantifying population representativeness of individual clinical studies. Journal of biomedical informatics. 2016;63:325-36.
16. Künzel SR, Sekhon JS, Bickel PJ, Yu B. Metalearners for estimating heterogeneous treatment effects using machine learning. Proceedings of the national academy of sciences. 2019;116(10):4156-65.
17. Wager S, Athey S. Estimation and inference of heterogeneous treatment effects using random forests. Journal of the American Statistical Association. 2018;113(523):1228-42.
18. Yuan C, Ryan PB, Ta C, Guo Y, Li Z, Hardin J, et al. Criteria2Query: a natural language interface to clinical databases for cohort definition. Journal of the American Medical Informatics Association. 2019;26(4):294-305.
19. Datta S, Lee K, Paek H, Manion FJ, Ofoegbu N, Du J, et al. AutoCriteria: a generalizable clinical trial eligibility criteria extraction system powered by large language models. Journal of the American Medical Informatics Association. 2024;31(2):375-85.
20. Kantor K, Morzy M. Machine learning and natural language processing in clinical trial eligibility criteria parsing: a scoping review. Drug Discovery Today. 2024;29(10):104139.
21. Jin Q, Wang Z, Floudas CS, Chen F, Gong C, Bracken-Clarke D, et al. Matching patients to clinical trials with large language models. Nature communications. 2024;15(1):9074.
22. Wornow M, Lozano A, Dash D, Jindal J, Mahaffey K, Shah N. Zero-Shot Clinical Trial Patient Matching with LLMs (2024). URL http://arxiv org/abs/240205125 ArXiv.2402.

23. Bornet A, Khlebnikov P, Meer F, Haas Q, Yazdani A, Zhang B, et al. Analysis of eligibility criteria clusters based on large language models for clinical trial design. Journal of the American Medical Informatics Association. 2025;32(3):447-58.

24. Li H, Pan W, Rajendran S, Zang C, Wang F. Empowering clinical trial design with agentic intelligence and real-world data. Nature Communications. 2026;17(1):5501.

25. Li X, Lee M, Li P, Liu X, James JK, Pellikka PA, et al. Optimizing Clinical Trial Protocols Using EHR-Derived Heterogeneous Treatment Effects. arXiv preprint arXiv:260716934. 2026.

26. Li X, James J, Pellikka P, Zong N. AERO: An AI Agent for Adaptive Eligibility Refinement and Optimization of Clinical Trial Criteria in Real-World Trial Emulation. medRxiv. 2026:2026.04. 30.26352142.